\documentclass[a4paper,fleqn]{cas-dc}
\usepackage[numbers]{natbib}
\usepackage{graphicx}
\usepackage{standalone}
\usepackage{pgfplots}
\pgfplotsset{compat=1.18}
\usepackage{algpseudocode} 
\usepackage{algorithm}
\usepackage{caption}
\usepackage{subcaption}
\usepackage{tabularx}

\def\tsc#1{\csdef{#1}{\textsc{\lowercase{#1}}\xspace}}
\tsc{WGM}
\tsc{QE}

\begin{document}
\let\WriteBookmarks\relax
\def\floatpagepagefraction{1}
\def\textpagefraction{.001}

\shorttitle{UnitFL: Low-Latency Heterogeneous Federated Learning across the Edge-Cloud Continuum}    


\title [mode = title]{UnitFL: Low-Latency Heterogeneous Federated Learning across the Edge-Cloud Continuum}  

\author[1]{Vid Rebol}
\ead{vidre@edu.aau.at}


\author[1]{Dragi Kimovski}[orcid=0000-0001-5933-3246]
\cormark[1]
\ead{dragi.kimovski@aau.at}

\cortext[1]{Corresponding author}

\affiliation[1]{organization={University of Klagenfurt}, 
            city={Klagenfurt},
            postcode={9020}, 
            country={Austria}}

            
\begin{abstract}
Federated Learning across the computing continuum faces severe challenges from device heterogeneity, data non-IIDness, and uneven global parameter training, which often lead to client drift, high orchestration overhead, and biased global updates. While existing strategies like layer freezing and dynamic dropout adapt to constrained devices, they frequently rely on computationally heavy greedy heuristics or suffer from uneven parameter training. To bridge this gap, this paper introduces \textbf{UnitFL}, a novel algorithm for neural network partitioning and resource-aware, in-advance task distribution. UnitFL replaces heavy greedy matching with a rolling-window unit distribution heuristic to guarantee structural training evenness while significantly reducing runtime overhead. Comprehensive evaluations across DenseNet-40 and ResNet-18 architectures under Gaussian and Uniform device capacity profiles demonstrate that UnitFL eliminates per-round computation overhead and achieves faster wall-clock execution times compared to state-of-the-art frameworks. Although trade-offs exist regarding low-power device utilization, UnitFL successfully establishes that structural training evenness and lower runtime overhead are highly achievable in heterogeneous FL environments.
\end{abstract}





\maketitle

\section{Introduction}\label{sec:Introduction}

Machine learning (ML) has emerged as a cornerstone of artificial intelligence (AI), driving significant breakthroughs across diverse industries by enabling statistical algorithms to automatically improve through experience. Leveraging deep neural network architectures extending to thousands of layers, modern ML serves as the core engine behind monumental AI achievements, including natural language generation (e.g., Gemini, ChatGPT), and solving scientific challenges like protein folding (e.g., AlphaFold) \cite{jumper2021highly}. Consequently, the deployment of ML models has become ubiquitous in the modern technological landscape.

Concurrently, real-world computing environments are evolving toward a multi-layered ecosystem, named computing continuum, spanning the Internet of Things (IoT), edge infrastructure, and centralized cloud data centers. Rather than relying on isolated infrastructures, the modern computing continuum seeks to orchestrate and distribute computational workloads seamlessly across these heterogeneous layers \cite{continuum_2024}. The computing continuum can provide seamless support for the modern ML-based applications, especially close to the edge of the network where the resources are limited. Extending the training beyond the cloud, at the edge where the data is generated, is highly desirable; in bandwidth-constrained, privacy-sensitive scenarios requiring personalization, localized edge training offers a compelling alternative to traditional centralized approaches.

To support machine learning across the computing continuum, Federated Learning (FL) enables decentralized edge devices to collaboratively train a shared global model while preserving data privacy and efficiently leveraging localized edge resources \cite{li2020review}. However, deploying FL in heterogeneous real-world environments poses severe challenges: participating devices vary widely in computational capabilities and hold non-IID, scarce, and unbalanced data, complicating client selection, fair participation, and model convergence. Although strategies like layer freezing \cite{cocofl_2023} adapt to hardware variations, and sub-model approaches tailor complexity to device capacities, these methods frequently cause uneven global parameter training \cite{fedrolex_2022}, a critical issue given that parameter training balance is essential for FL optimization, or rely on computationally heavy server-side orchestration heuristics. Collectively, these limitations widen the performance gap between FL and centralized training while hindering scalability, efficiency, fairness, and model accuracy across the continuum.

To bridge the performance difference between distributed and centralized paradigms, recent literature has explored heterogeneity-aware FL frameworks. Methodologies utilizing selective training techniques, such as dynamic dropout or layer freezing, significantly lower communication overhead. Notable approaches include dynamic dropout mechanisms like Distreal \cite{distreal_rapp_2022}, Helios \cite{helios_2021}, HeteroFL \cite{heterofl_2021}, and Fjord \cite{fjord_2021}. Furthermore, frameworks like CoCoFL \cite{cocofl_2023} leverage a combination of layer freezing and quantization to enable efficient learning on constrained devices.

To this end, this paper introduces a novel algorithm for neural network partitioning and resource-aware, in-advance task distribution, named UnitFL. Designed for FL frameworks that employ per-device computation reduction via layer freezing and quantization, our approach prioritizes structural simplicity, systemic fairness, and even workload distribution. Specifically, the key contributions of this paper are as follows:
\begin{enumerate}
\item We analyze and demonstrate the explicit impact of global parameter training evenness on improving client fairness and overall model accuracy in heterogeneous FL environments.
\item We propose an in-advance training distribution strategy and evaluate its ability to reduce total wall-clock training time compared to conventional dynamic matching heuristics.
\item We provide a comprehensive performance analysis of layer-freezing FL algorithms under diverse device pool capacity profiles, assessing their robustness across distinct statistical distributions.
\end{enumerate}

The remainder of this paper is organized as follows. Section~\ref{sec:relatedWork} reviews related literature in heterogeneous federated learning. Section~\ref{sec:methodology} details the proposed UnitFL in-advance task distribution and partitioning algorithm. Section~\ref{sec:architecture} provides information on architecture of the UnitFL and details on the implementation. Section~\ref{sec:evaluation} describes the experimental setup, testbed environment, and Section~\ref{sec:results} presents a comprehensive analysis of the empirical results. Finally, Section~\ref{sec:conclusion} concludes the paper and outlines directions for future work.

\section{Related Work}\label{sec:relatedWork}

Deploying Federated Learning across the computing continuum requires addressing the inherent diversity in device processing power, memory, and bandwidth. While early solutions like Federated Averaging ($\text{FedAvg}$) \cite{mcmahan_2017} successfully established the core FL paradigm, they primarily relied on the assumption of computational homogeneity across client devices. In real-world edge networks, such uniformity is virtually non-existent, often leading to severe straggler effects and high client dropouts. Consequently, recent literature has increasingly concentrated on mitigating hardware heterogeneity through dropout-based submodels, partial training and topology based strategies.

\subsection{Dropout-Based Submodel Extraction}
Early efforts to mitigate computational and communication bottlenecks leveraged stochastic network pruning. Caldas et al. \cite{fd_caldas} introduced \textit{Federated Dropout}, which zeroes out a fixed percentage of activations in fully connected layers or filters in convolutional layers to construct compact submodels. While effective at reducing resource footprint without sacrificing final accuracy, standard Federated Dropout does not explicitly adapt to varying per-device hardware capabilities. To address this, \textit{FedDrop} \cite{feddrop_2022} extends the dropout mechanism by dynamically tuning the dropout rate based on a client's specific resource budget, structurally shrinking layers to match client capacities.

While FedDrop primarily targets fully connected layers, \textit{DISTREAL} \cite{distreal_rapp_2022} focuses on convolutional layers, demonstrating empirically that convolutions represent the primary computational bottleneck in edge training. DISTREAL stochastically drops entire filters using dropout vectors derived from an \textit{in-advance} Design Space Exploration mapped to device constraints. 

To optimize performance with modern matrix-based machine learning libraries, \textit{FjORD} \cite{fjord_2021} introduced Ordered Dropout, where neurons are pruned sequentially rather than randomly. This structure ensures that smaller submodels are strictly nested within larger ones. FjORD manages client variance via device clustering, executing intermediate inter-cluster aggregation before performing data-weighted global updates. Similarly, \textit{HeteroFL} \cite{heterofl_2021} generates nested subsets by structurally shrinking the width of hidden layers using a tunable shrinkage ratio. Unlike FjORD, HeteroFL avoids clustering and instead updates global parameters by taking a running average strictly from the clients that trained those specific parameters.

A severe limitation inherent to early nested submodel approaches (\textit{e.g.}, HeteroFL and FjORD) is the phenomenon of uneven global parameter training. Because smaller submodels are strictly nested within larger ones, the parameters residing in the base layers or initial channels are trained significantly more frequently than those at the margins. \textit{FedRolex} \cite{fedrolex_2022} identified this bias as a primary driver of sub-optimal convergence and accuracy degradation. To guarantee training evenness, FedRolex implements a dynamic rolling window submodel extraction scheme, successfully ensuring that all global parameters receive an identical number of gradient updates over time.

Despite this advancement, contemporary frameworks like FedRolex rely heavily on dynamic, runtime server-side heuristics to track, partition, and assign submodels. When deployed across a highly fragmented computing continuum, this introduces immense client-matching overhead and high computational complexity at the coordinator node. Furthermore, width-scaling based approaches exhibit ineffective training on weaker devices and tightly coupled communication and computation reductions \cite{cocofl_2023}. Notably, existing layer-freezing frameworks have yet to integrate parameter evenness or study how structural capacity distributions (such as Gaussian or Uniform client distributions) affect convergence. This exposes a clear gap for a static, resource-aware, in-advance task distribution model that guarantees parameter evenness while eliminating runtime orchestration overhead.

\subsection{Alternative Partial Training and Topology-Based Strategies}
Departing from conventional dropout techniques, recent architectures exploit layer-wise freezing and structural modifications. \textit{CoCoFL} \cite{cocofl_2023} couples layer freezing with quantization to execute highly efficient learning on constrained devices. In this framework, weaker devices are assigned a subset of active layers to train, while the remaining layers are frozen and quantized to conserve memory and bandwidth. 

Alternatively, \textit{RingSFL} \cite{ringsfl} restructures the network topology entirely by arranging clients into a logical ring configuration. The central server dictates a propagation length for each device based on its capability. The model is then trained sequentially via device-to-device communication during both forward and backward passes, enabling deeply constrained edge nodes to participate effectively.

\subsection{Research Ambition}
This work adopts the non-dropout layer freezing and quantization framework to maximize raw resource savings, while systematically eliminating the core drawbacks of prior works like CoCoFL \cite{cocofl_2023}. Our ambition targets three aspects:
\begin{itemize}
    \item \textbf{Guaranteed Training Evenness:} We eliminate block-wise client drift by tracking parameter updates and ensuring that all global network blocks experience identical exposure frequencies during training.
    \item \textbf{Elimination of Scheduling Overhead:} Instead of relying on expensive server-side lookups or runtime greedy selection heuristics that calculate capabilities every single round, we introduce an algorithmic, resource-aware task distribution computed completely \textit{in advance}.
    \item \textbf{Robust Heterogeneity Evaluation:} We extensively stress-test our approach under complex, realistic client hardware distributions modeled via both Gaussian and Uniform statistical parameters. This directly evaluates system predictability and fairness across highly realistic edge continuum.
\end{itemize}

\section{Methodology}
\label{sec:methodology}

This section introduces \textbf{UnitFL}, an adaptive Federated Learning framework designed to mitigate hardware heterogeneity across edge clients through structural neural network partitioning and balanced workload distribution. UnitFL eliminates the computational and communication bottlenecks typical of heterogeneous edge environments by decomposing a global model into balanced sub-models, termed \textit{units}. 

\subsection{System Overview}
\label{ssec:overview}

\begin{figure}
  \centering
  \includegraphics[width=\linewidth]{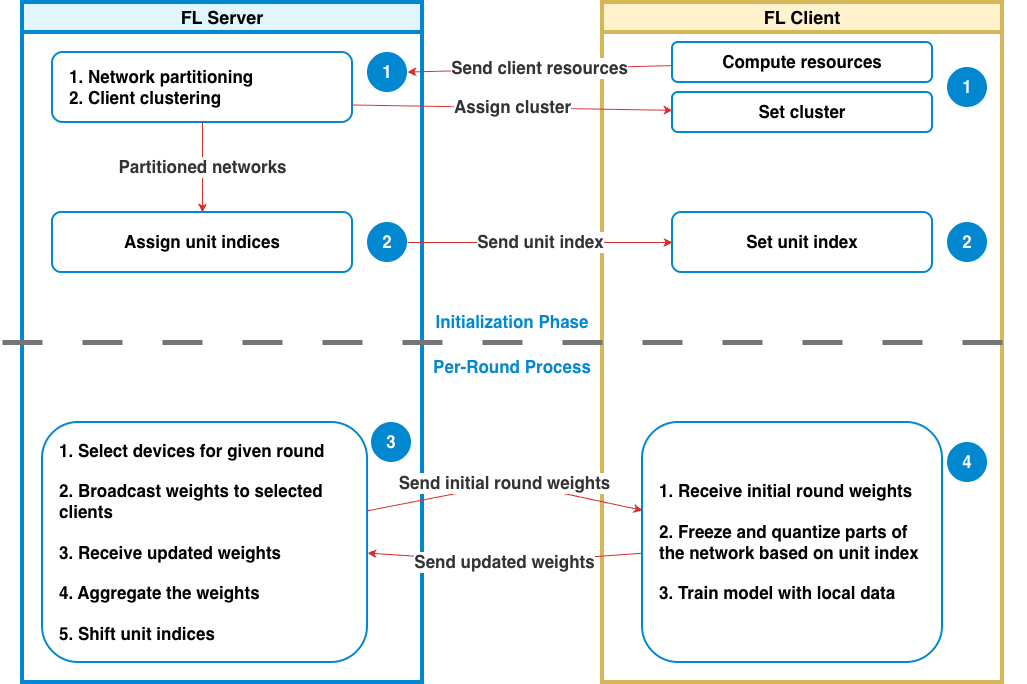}
  \caption{UnitFL overview: (1) NN partitioning and (2) Client matching during initialization, followed by the per-round execution loop spanning (3) Server aggregation and (4) Client local training.}
  \label{fig:alg-overview}
\end{figure}

As illustrated in Figure~\ref{fig:alg-overview}, the UnitFL lifecycle operates in two primary phases: an \textit{Initialization Phase} and a \textit{Per-Round Execution Phase}. 

\begin{enumerate}
    \item \textbf{Initialization Phase:} The FL server ingests the global NN topology and executes network partitioning to derive homogeneous units. Concurrently, clients are clustered based on profiled hardware capabilities (compute, memory, and bandwidth). The server then maps appropriate unit configurations to matching device clusters to guarantee bounded local execution times.
    \item \textbf{Per-Round Phase:} In each communication round, the server selects a subset of active clients and broadcasts the global weights. Participating clients extract their assigned submodels, freeze and quantize non-target layers to minimize overhead, and train on local data. Post-training, clients upload only the sparse active parameters. The server aggregates these updates and shifts the unit indices per cluster to ensure uniform global convergence.
\end{enumerate}

The mathematical notations and system variables utilized throughout this framework are defined in Table~\ref{tab:notations}.

\begin{table}
    \centering
    \caption{System Notations and Parameter Definitions}
    \label{tab:notations}
    \begin{tabularx}{\columnwidth}{l X}
    \toprule
    \textbf{Notation} & \textbf{Explanation} \\
    \midrule
    $NN$ & Global Neural Network \\
    $D$ & Total set of edge devices \\
    $T, S, M$ & Computation time, communication, and memory constraints \\
    $C$ & Set of device capabilities: $C = \{T, S, M\}$ \\
    $CL$ & Clustered device sets based on capability profiles \\
    $N_{CL}$ & Total number of hardware clusters \\
    $u_n$  & Structural unit containing $n$ designated target blocks \\
    $u_{n,i}$ & Unit $u_n$ located at position index $i$ \\
    $u_n^j$ & Unit $u_n$ assigned to cluster $j$ \\
    $U_{NN}$ & Complete set of valid architectural units for the given $NN$ \\
    $N_u$ & Total number of units partitioning the $NN$ \\
    $N$ & Total number of structural blocks in the global model \\
    $NN_n$ & Partitioned model variant adhering to unit configuration $u_n$ \\
    $NN_n^j$ & Model partition optimized for cluster $j$ \\
    $r, R$ & Current communication round and maximum round threshold \\
    $w^{(r)}$ & Global model parameters at round $r$ \\
    $w_{\text{train}}$ & Active parameter subset assigned for local gradient updates \\
    $w_{\text{quant}}$ & Frozen parameter subset subjected to quantization \\
    $\tilde{w}_{\text{train}}$ & Locally optimized parameter updates from a client \\
    \bottomrule
    \end{tabularx}
\end{table}

\subsection{Neural Network Partitioning and Client Matching}
\label{ssec:partitioning}

To preserve positional symmetry and prevent uneven training of global parameters, the model is decoupled into layer sets termed \textit{blocks}. The global architecture is partitioned into $N_u$ approximately equal components based on block counts. If the total blocks $N$ are perfectly divisible by the target unit length $n$, then $N_u = N/n$; otherwise, an asymmetric remainder unit is appended such that $N_u = \lfloor N/n \rfloor + 1$. This flexible splitting heuristic expands the valid sub-model configuration space without compromising structural alignment. The overall execution flow of the proposed model partitioning procedure is detailed in Algorithm~\ref{alg:part}. The routine begins by initializing the required parameters and empty candidate sets (Lines~1--4). The core partitioning logic is executed within an outer loop (Lines~5--24) that iteratively evaluates varying unit sizes based on a dynamic divisor ($div$). To ensure unique unit configurations, duplicate unit lengths are skipped via a conditional check (Lines~7--10). For each unique unit size, an inner loop (Lines~13--22) iterates through the global model blocks to construct sub-models; it handles standard uniform submodel assignments when complete blocks are available (Lines~17--18) while isolating any remaining asymmetric rightmost submodel (Lines~15--16). Once a unit configuration is constructed, the state is updated and the divisor is incremented (Lines~20--23). Finally, upon exiting the loop, the full model configuration ($NN_N$) is appended to complete the valid search space (Lines~25--26).

\begin{algorithm}
\caption{Neural Network Partitioning Heuristic}\label{alg:part}
\begin{algorithmic}[1]
\State \textbf{Input:} Global network $NN$, Total block count $N$
\State \textbf{Output:} Unit set $U_{NN}$, Partitioned architectures $NET=\{NN_N, NN_1, \dots, NN_{n}\}$
\State $n \gets 0, \quad div \gets 2$  
\State $U_{NN} \gets \{\}, \quad NET \gets \{\}$
\While{$n \neq 1$}   
    \State $n \gets \lfloor N/div \rfloor$
    \If{$u_n \in U_{NN}$}
        \State $n \gets n + 1$
        \State \textbf{continue}
    \EndIf
    \State $U_{NN}\text{.append}(u_n)$
    \State $i \gets 0$
    \While{$i < N$}
        \State $ind \gets i/n$
        \If{$(i+n) > N$}
            \State Generate $u_{n,ind}$ \Comment{Isolate rightmost submodel: $|u_{n,i}| = N \pmod n$}
        \Else
            \State Generate $u_{n,ind}$ \Comment{Standard submodel assignment: $|u_{n,i}| = n$}
        \EndIf
        \State $NET\text{.append}(NN_n)$
        \State $i \gets i + n$     
    \EndWhile
    \State $div \gets div + 1$  
\EndWhile
\State $NET\text{.append}(NN_N)$ \Comment{Include full model configuration as a valid training unit}
\State $U_{NN}\text{.append}(u_N)$
\end{algorithmic}
\end{algorithm}

\begin{figure}
  \centering
  \begin{tikzpicture}
\begin{axis}[
    width=\linewidth,
    height=0.75\linewidth,
    font=\footnotesize,
    title style={font=\small, align=center},   
    title={DenseNet Training Time (1 Block)},
    xlabel={Trained block indices (others frozen)},
    ylabel={Training time (hours)},
    ymin=0, ymax=0.85,
    ytick={0, 0.2, 0.4, 0.6, 0.8}, 
    yticklabel style={/pgf/number format/fixed, /pgf/number format/precision=1},
    symbolic x coords={0,1,2,3,4,5,6,7,8,9,10,11,12,13,14,15,16,17,18,19,20,21},
    xtick=data,
    xticklabel style={rotate=90, anchor=east, font=\tiny}, 
    ybar,
    bar width=2.5pt, 
    fill=orange,
    draw=orange,
    enlarge x limits=0.03,
    ylabel shift=-3pt,
    xlabel shift=-2pt
]

\addplot coordinates {
    (0, 0.81)
    (1, 0.805)
    (2, 0.755)
    (3, 0.705)
    (4, 0.655)
    (5, 0.59)
    (6, 0.535)
    (7, 0.443)
    (8, 0.398)
    (9, 0.384)
    (10, 0.377)
    (11, 0.367)
    (12, 0.352)
    (13, 0.315)
    (14, 0.298)
    (15, 0.303)
    (16, 0.301)
    (17, 0.306)
    (18, 0.295)
    (19, 0.283)
    (20, 0.266)
    (21, 0.258)
};

\end{axis}
\end{tikzpicture} 
  \caption{Example of normalized execution time variance across individual DenseNet blocks during isolated training (remaining blocks frozen). Indices tracking lower values represent layers proximal to the input.}
  \label{fig:block-resources}
\end{figure}
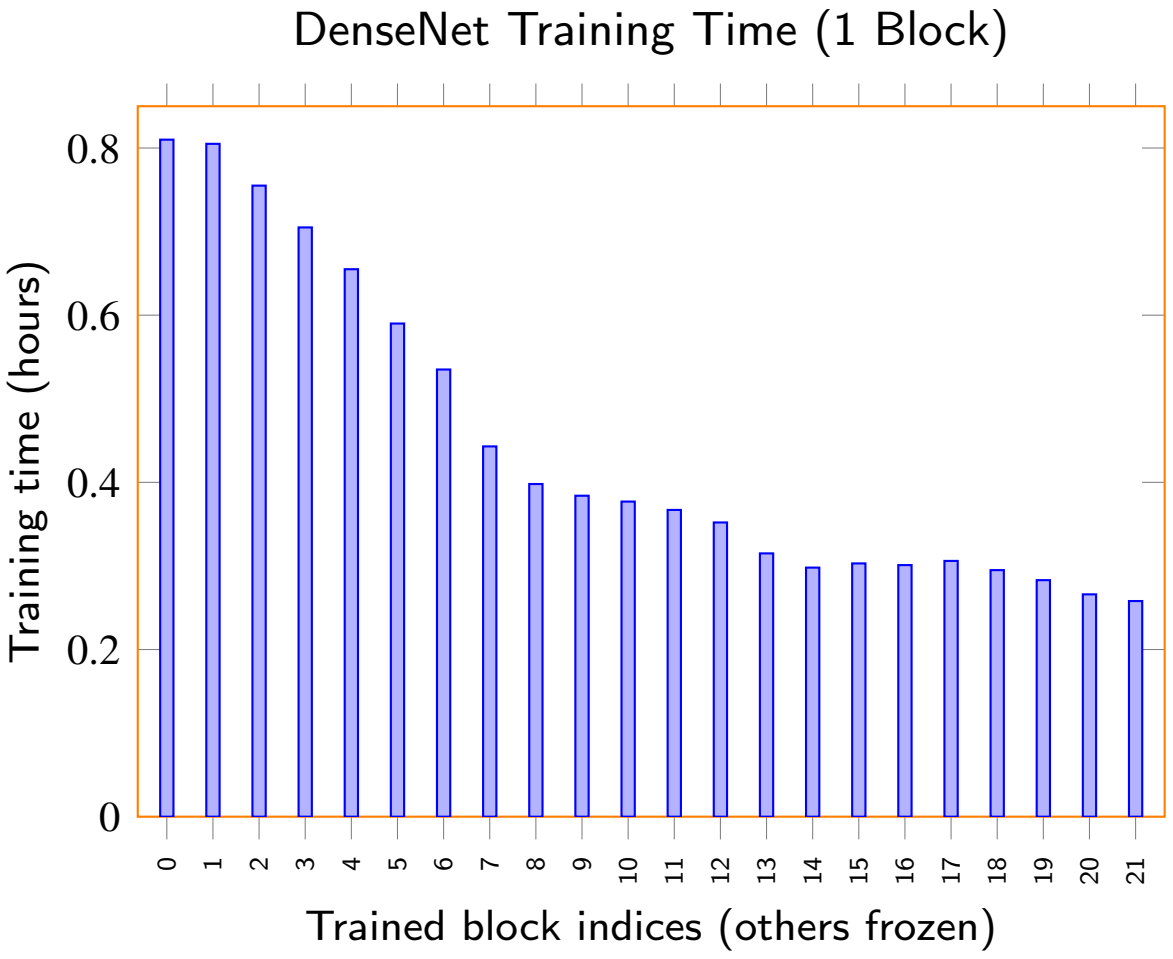

Following configuration generation, an offline profiling routine evaluates the processing time ($T$), memory footprint ($M$), and transmission footprint ($S$) for each submodel relative to full-model training. Profiling data confirms that layers positioned closer to the input data demand significantly longer backpropagation chains, increasing resource consumption relative to output-adjacent layers (see Figure~\ref{fig:block-resources} for DenseNet example). This implies that layers trained in full precision closer to the input require more time and, consequently, greater computational resources. Therefore, existing approaches frequently deploy the layers closer to the input on more powerful devices, while assigning the remaining layers to devices with more limited computational resources.

To mitigate positional training bias, where low-tier edge clients exclusively train downstream layers, UnitFL deploys hierarchical clustering to group devices into $N_{CL}$ distinct performance tiers.

The server maps client clusters to the largest viable unit configurations that satisfy the constraints of the weakest node in that cluster, maximizing resource utilization. The hierarchical client-to-cluster matching procedure is detailed in Algorithm~\ref{alg:cmatch}. The algorithm initializes by processing the active device pool $D$ (Lines~1--2), where hardware capacity metrics—comprising compute power ($T$), transmission capacity ($S$), and memory limits ($M$)—are extracted for each participating device (Lines~3--5). These collected metrics are aggregated into a capability matrix $C$ to group heterogeneous devices into $N_{CL}$ clusters via hierarchical clustering, followed by the initialization of cluster configuration bindings (Lines~6--10). Next, the core assignment loop iterates through each cluster (Lines~11--19) and evaluates candidate unit configurations in descending order of size (Line~12). For each candidate, the maximum resource demands across sub-models are retrieved (Line~13) and verified against the resource constraints of the weakest device in the given cluster (Line~14). Once a viable configuration satisfying the bottleneck constraints is identified, it is bound to the cluster, and the search for that cluster terminates to maximize unit utilization (Lines~15--17).

\begin{algorithm}
\caption{Hierarchical Client-to-Cluster Matching}\label{alg:cmatch}
\begin{algorithmic}[1]
\State \textbf{Input:} Cluster count $N_{CL}$, Active device pool $D$, Configurations $U_{NN}$, Architectures $NET$
\State \textbf{Output:} Cluster sets $CL$, Cluster-specific network layouts $NET^{j} = \{NN_n^1, NN_n^2, \dots, NN_n^j\}$
\For{each device $i \in D$}
    \State $T_i, S_i, M_i \gets \text{compute\_power}(i)$ \Comment{Extract hardware metrics}
\EndFor
\State $C \gets [[T_0, S_0, M_0], \dots, [T_{|D|-1}, S_{|D|-1}, M_{|D|-1}]]$
\State $CL \gets \text{hierarchical\_clustering}(C, N_{CL})$   
\For{each cluster $j \in CL$}
    \State $u_n^j \gets \text{None}$
\EndFor
\For{each cluster $j \in CL$}
    \For{each unit $u_n \in \text{sorted}(U_{NN}) = \{u_N, u_{n}, \dots, u_1\}$}
        \State $T_{n,\max}, S_{n,\max}, M_{n,\max} \gets \max(T(NN_n)), \max(S(NN_n)), \max(M(NN_n))$
        \If{$\min(T_j) \geq T_{n,\max} \land \min(S_j) \geq S_{n,\max} \land \min(M_j) \geq M_{n,\max}$}
            \State $u_n^j \gets u_n$ \Comment{Bind target configuration to cluster profile}
            \State \textbf{break}
        \EndIf
    \EndFor
\EndFor
\end{algorithmic}
\end{algorithm}

\subsection{Workload Distribution and Periodic Shifting}
\label{ssec:wdist}

To minimize inter-round orchestration overhead, UnitFL establishes a deterministic, pre-scheduled workload distribution scheme. Rather than applying runtime random submodel selection, clients are systematically mapped to distinct model blocks within their cluster-approved bounds. 

\begin{figure}
    \centering
    \begin{subfigure}[b]{\linewidth}
        \centering
        \includegraphics[width=\linewidth]{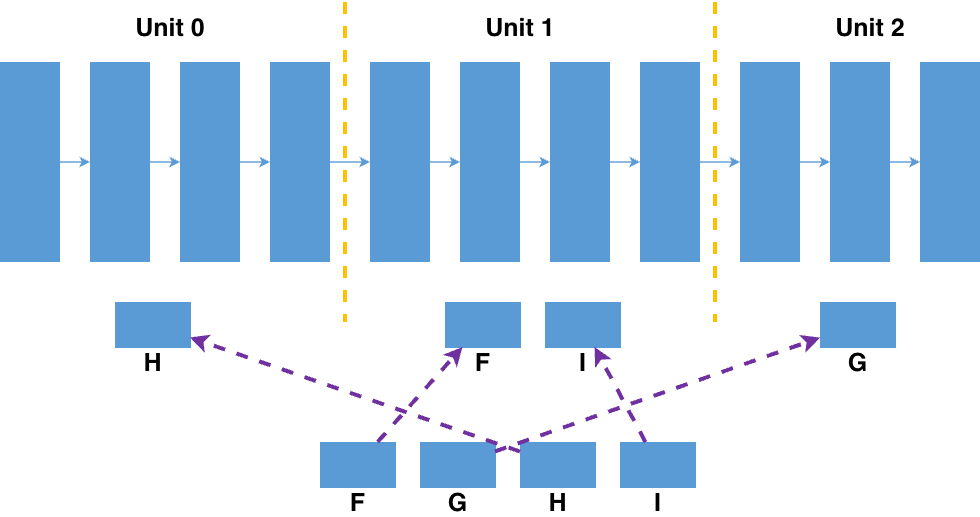} 
        \caption{Before update}
        \label{fig:before_cycling}
    \end{subfigure}
    
    \vspace{0.3cm} 
    
    \begin{subfigure}[b]{\linewidth}
        \centering
        \includegraphics[width=\linewidth]{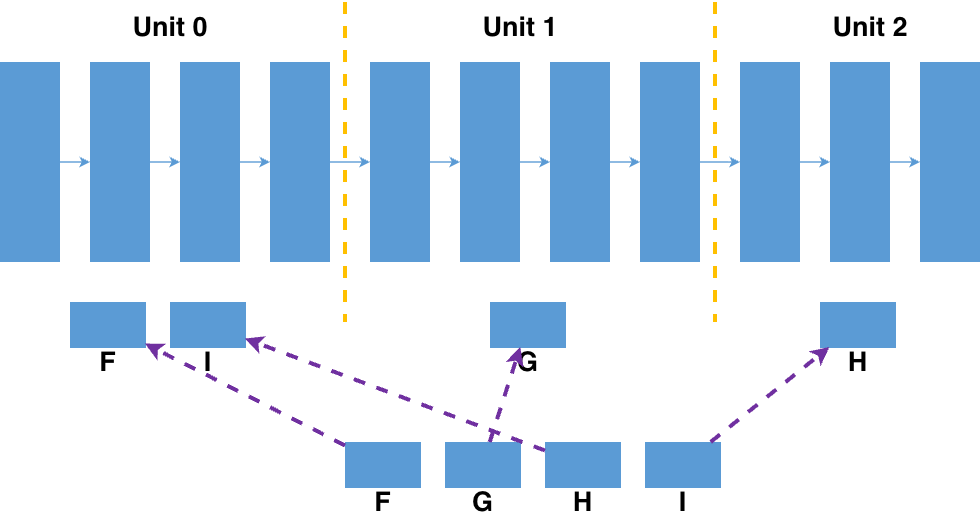} 
        \caption{Round update}
        \label{fig:cycling}
    \end{subfigure}
    
    \caption{Static workload assignment example mapping a 4-block targeted unit configuration ($u_4^j$) across four heterogeneous clients ($F, G, H, I$)}
    \label{fig:cluster_mid_comparison}
\end{figure}

To illustrate the distribution and shifting Figure ~\ref{fig:before_cycling} traces an execution snapshot for a 4-client cluster processing an 11-block NN segmented into 4-block training target domains. To prevent local data distribution bias and overfitting, assigned unit windows shift cyclically by one position index at the end of each training round: 
$$\text{i.unit\_index} \gets (\text{i.unit\_index} + 1) \pmod{N^j_u}$$
This dynamic shift occurs independently of active client sampling, maintaining global model convergence invariance and providing robust protection against mid-round client dropouts. The structure after a round update step is shown in Fig.~\ref{fig:cycling}.

\subsection{Partial Freezing, Operator Fusion, and Quantization}
\label{ssec:ffq}

To maximize training efficiency on resource-constrained devices, out-of-scope model blocks are managed using a localized freezing and INT8 quantization pipeline. $NN$ blocks are classified into three computational groups based on their role and relative structural positioning:
\begin{itemize}
    \item \textbf{Type (a) - Active Blocks:} Complete standard forward pass, local error gradient calculation, and backpropagation.
    \item \textbf{Type (b) - Early Frozen Blocks:} Located prior to the active training block; these require only a forward pass execution.
    \item \textbf{Type (c) - Late Frozen Blocks:} Located downstream from the active training block; these require forward pass processing and intermediate gradient tracking relative to the inputs.
\end{itemize}

Freezing non-target blocks (Type (b) and Type (c)) voids redundant gradient computation, matches activation memory requirements to the active submodel size, and limits client uplink transmissions to the active parameters.

To further lower runtime overhead, adjacent Convolutional ($CL$) and Batch Normalization ($BN$) layers within Type (b) and Type (c) configurations are fused. Operating under inference or static tracking conditions, the BN transformation is expressed as:
\begin{equation}
\label{eq:bn}
    y_{i_{BN}} = \frac{\gamma_i}{\sqrt{\sigma^2_i + \epsilon}} y_{i_{CL}} + \left(\frac{- \mu_i\gamma_i}{\sqrt{\sigma^2_i + \epsilon}} + \beta_i\right)
\end{equation}
Substituting the native convolution definition $y_{i_{CL}} = W_i \cdot x$ into Eq.~\ref{eq:bn} yields an optimized, direct linear formulation:
\begin{equation}
    y_{i_{BN}} = (\hat{\gamma_i}W_i) \cdot x + \hat{\beta_i} = \hat{W_i} \cdot x + \hat{\beta_i}
\end{equation}
where $\hat{W_i}$ represents the fused tensor weights and $\hat{\beta_i}$ denotes the absolute combined bias vector. 

Following operator fusion, Type (b) and Type (c) blocks undergo static INT8 quantization, substituting lower-overhead 8-bit integer tensor operations for default FP32 operations during forward and backward propagation steps.

\subsection{Unified Framework Integration and Runtime Flow}
\label{ssec:runtime}

The overall coordination and runtime execution of the UnitFL framework are detailed across Algorithm~\ref{alg:fl_server} and Algorithm~\ref{alg:fl_client}. On the server side, Algorithm~\ref{alg:fl_server} begins with an offline initialization phase (Lines~1--5), invoking model partitioning (Algorithm~\ref{alg:part}) and client matching (Algorithm~\ref{alg:cmatch}) before randomly initializing global model parameters $w^{(1)}$. Over $R$ communication rounds (Lines~6--20), the server selects active devices, broadcasts current global weights, and collects local parameters back from clients (Lines~7--11). It then performs block-aware weighted aggregation (Lines~12--15) to update global weights $w_b^{(r+1)}$ based on node contribution coverage for each block $b$. To ensure balanced block coverage, a cyclic synchronous index shift is applied across all cluster clients (Lines~16--19). On the edge side, Algorithm~\ref{alg:fl_client} details the local optimization flow executed during each round (Lines~1--6); each client receives the global baseline, applies a masking routine to isolate its assigned trainable and quantized submodels based on its current unit index (Lines~3--4), trains the local parameter set on dataset $D_c$ (Line~5), and returns the update $\tilde{w}_{\text{train}}$ to the server (Line~6).

\begin{algorithm}
\caption{UnitFL Server-Side Coordination Loop}\label{alg:fl_server}
\begin{algorithmic}[1]
\State \textbf{Input:} Network configuration $NN$, Blocks $N$, Cluster limit $N_{CL}$, Node pool $D$
\State \textbf{Output:} Optimally converged global weights $w^{(R)}$
\State $U_{NN}, NET \gets \text{partition}(NN, N)$ \Comment{Reference Algorithm~\ref{alg:part}}
\State $CL, NET^j \gets \text{cmatch}(N_{CL}, D, U_{NN}, NET)$ \Comment{Reference Algorithm~\ref{alg:cmatch}}
\State $w^{(1)} \gets \text{random\_initialization}()$
\For{each round $r = 1, 2, \dots, R$}
    \State $D^{(r)} \gets \text{select\_active\_devices}(D)$
    \State Broadcast global weights $w^{(r)}$ to client subset $D^{(r)}$
    \For{each selected node $i \in D^{(r)}$} \Comment{Client Synchronization Block}
        \State Receive localized weight updates $\tilde{w}_{\text{train},i}$ from client $i$ 
    \EndFor 
    \For{each structural block $b \in N$} \Comment{Block-Aware Weighted Aggregation}
        \State Isolate contributing nodes: $D_b \gets \{i \mid \tilde{w}_{\text{train},i} \text{ covers block } b\}$
        \State $w_b^{(r+1)} \gets \left(1 - \frac{|U_b|}{|U^{(r)}|}\right) \cdot w_b^{(r)} + \frac{1}{|U^{(r)}|} \sum_{i \in U_b} \tilde{w}_{\text{train},i}(b)$
    \EndFor
    \For{each cluster $j \in CL$} \Comment{Cyclic Synchronous Index Shift}
        \For{each individual client $i \in j$}
            \State $i\text{.unit\_index} \gets (i\text{.unit\_index} + 1) \pmod{N^j_u}$
        \EndFor
    \EndFor
\EndFor
\end{algorithmic}
\end{algorithm}

\begin{algorithm}
\caption{UnitFL Local Client Training Routine}\label{alg:fl_client}
\begin{algorithmic}[1]
\State \textbf{Input:} Node identifier $i$, Cluster identity $j$, Cluster topology map $NN_n^j$, Index pointer $i\text{.unit\_index}$
\State \textbf{Output:} Sparse parameter gradient updates $\tilde{w}_{\text{train}}$
\State Receive global parameter baseline $w^{(r)}$ from cloud server
\State $(w_{\text{train}}, w_{\text{quant}}) \gets \text{apply\_mask}(NN_n^j, i\text{.unit\_index}, w^{(r)})$
\State $\tilde{w}_{\text{train}} \gets \text{train\_submodel}(w_{\text{train}}, w_{\text{quant}})$ using local dataset partition $D_c$
\State Transmit localized target parameters $\tilde{w}_{\text{train}}$ back to server infrastructure
\end{algorithmic}
\end{algorithm}

\section{System Architecture and Implementation}
\label{sec:architecture}

The architectural implementation of \textbf{UnitFL} extends the foundational Federated Learning paradigm to address client resource heterogeneity. Developed in Python using the PyTorch library, the framework implements structural neural network $NN$ partitioning, hardware profiling, and multi-tier device clustering. This section details the core software sub-systems, resource estimation components, and low-level quantization network modules that compose the UnitFL ecosystem.

\subsection{UnitFL Architecture}
\label{ssec:arch_infrastructure}

UnitFL is composed of three primary input components during its initialization phase: the target global NN, the distributed client pool, and the target training datasets. The framework uses PyTorch for core tensor computations and model management, leveraging its native support for INT8 execution primitives. Device clustering is driven by \texttt{scikit-learn}, grouping simulated edge nodes based on three-dimensional resource vectors mapping execution time ($T$), memory footprint ($M$), and network bandwidth ($S$). 

During initialization, the server segments the global network into block-based structural units (Algorithm~\ref{alg:part}) and profiles them to establish baseline resource configurations. The server then maps these configurations to device clusters (Algorithm~\ref{alg:cmatch}). While high-tier server nodes ingest larger submodels or the complete network structure, low-tier mobile clients are targeted with compact, low-overhead structural units. Dataset preprocessing handles data heterogeneity by implementing modular data-splitting routines that simulate varying levels of non-IID (Independent and Identically Distributed) data across the node topology.

\subsection{Resource Profiling Engine}
\label{ssec:profiling_engine}

The profiling engine operates as a decoupled script that generates hardware-specific performance dictionaries stored in JSON format. This component evaluates the exact runtime costs of localized training configurations across distinct CPU architectures (e.g., x86\_64 and ARM). The engine measures three primary resource pillars:

\begin{itemize}
    \item \textbf{Computation Time ($T$):} Tracked monotonically across standard mini-batches. It encompasses the complete optimization loop: forward propagation, gradient reset operations (\texttt{zero\_grad}), backward error propagation, and optimizer parameter updates.
    \item \textbf{Memory Footprint ($M$):} Captured via the Linux kernel system call \texttt{getrusage()} using the \texttt{RUSAGE\_SELF} flag. The engine queries the maximum resident set size (\texttt{ru\_maxrss}) during execution and subtracts baseline process overhead (e.g., library imports) to isolate the net runtime memory required for model weights and batch activations.
    \item \textbf{Communication Footprint ($S$):} Calculated by inspecting the dimensions of the model's \texttt{state\_dict}. The engine measures the precise serialization volume by filtering for learnable parameters that require explicit gradient tracking (\texttt{requires\_grad=True}), omitting frozen layers to minimize uplink payloads.
\end{itemize}

\subsection{Software Class Hierarchy and Object Model}
\label{ssec:software_hierarchy}

The system architecture relies on an object-oriented, multi-level inheritance model that builds upon standard synchronous FL abstractions, categorizing duties cleanly between the orchestration server and local devices:

\subsubsection{Server Class Architecture}
The orchestration logic is structured hierarchically: 
\begin{itemize}
    \item \texttt{FedAvgServer} implements baseline client selection, network broadcast loops, and basic weight aggregation.
    \item \texttt{CoCoFLServer} modifies weight aggregation by weighting parameter updates based on layer activation frequencies to accommodate partial updates.
    \item \texttt{UnitFLServer} introduces the core contributions of this work: hardware clustering routines, cluster-to-unit mapping, and post-round cyclic unit shifting to redistribute the training workload among nodes.
\end{itemize}

\subsubsection{Device Class Architecture}
Client behavior mirrors this inheritance path: 
\begin{itemize}
    \item \texttt{FedAvgDevice} executes standard full-precision local training loops.
    \item \texttt{CoCoFLDevice} integrates partial freezing pipelines and restricts the state dictionary extraction to active layers.
    \item \texttt{UnitDevice} maintains state variables for individual hardware constraints, tracking its assigned \texttt{cluster} profile, the local \texttt{unit\_index}, and the matching structural submodel mask.
\end{itemize}

\subsection{Quantized Network Modules}
\label{ssec:quantized_modules}

To execute partial freezing and low-overhead propagation, UnitFL implements specialized, position-aware neural network modules that subclass \texttt{torch.nn.Module}. Layers are dynamically compiled into specific structural representations depending on their position relative to the active training block:

\begin{enumerate}
    \item \textbf{Full Precision Blocks:} Standard layers that perform standard forward operations and track full backpropagation gradients.
    \item \textbf{Forward-Quantized Blocks (\texttt{QFW}):} Early frozen layers requiring only forward passes. These blocks integrate fused Convolution-Batch Normalization operators executed entirely in INT8 precision. If a \texttt{QFW} block precedes an active full-precision layer, it handles runtime tensor dequantization back to FP32.
    \item \textbf{Backward-Quantized Blocks (\texttt{QBW}):} Downstream frozen layers that must pass error gradients backward to earlier active blocks. These modules execute both forward passes and intermediate backpropagation chains using quantized INT8 arithmetic, drastically reducing execution time and activation memory limits.
\end{enumerate}

Full Precision Blocks, \texttt{QFW} Blocks, and \texttt{QBW} Blocks correspond to type (a), (b), and (c) blocks from subsection \ref{ssec:ffq}, respectively. To preserve model state consistency across mixed-precision domains, the quantized blocks use custom pre-hooks registered via PyTorch's \texttt{load\_state\_dict} lifecycle. These hooks intercept the parameter ingestion phase, extracting and enforcing scale factors and running batch normalization statistics alongside the default tensor weights and biases. This architecture ensures that backend INT8 integer math maps correctly onto the wider INT16/32 accumulation registers during runtime execution.

\section{Experimental Evaluation}
\label{sec:evaluation}

This section details the experimental design, including the hardware testbed, evaluation metrics, and operational scenarios used to evaluate the proposed \textit{UnitFL} framework against the baseline.

\subsection{Testbed Infrastructure}
\label{ssec:testbed}

Experiments were conducted on a emulated distributed network of 100 heterogeneous devices following the implementation in~\cite{cocofl_2023}. The emulation infrastructure runs on an enterprise Cloud with seven servers. One of the seven servers were used, operating Ubuntu Linux 22.04 LTS equipped with an Intel Xeon Gold 5218 CPU (2.30\,GHz, 64 cores), 754\,GB RAM, an NVIDIA Quadro RTX 8000 GPU (48\,GB VRAM), and an NVIDIA RTX A6000 GPU (48\,GB VRAM). 

To ensure execution fidelity, profiling of all NNs used for validation was run on the test server. Each experimental trial utilized one CPU core and $<10\%$ of GPU memory, with total runtime spanning 2 to 5 hours per run. Notably, when model layers were frozen or quantized, PyTorch's execution fallback required training on the CPU, as PyTorch does not natively support GPU training for quantized neural networks. Hardware performance fluctuations caused by multi-tenant server activity were mitigated by executing five independent runs per experiment across different random seeds and reporting average metrics.

\subsection{Evaluation Metrics}
\label{ssec:metrics}

System performance is evaluated across classification accuracy, algorithmic fairness, convergence loss, execution latency, and resource allocation efficiency:

\subsubsection{Classification Accuracy (CA)}
Evaluated on the global test dataset every round and recorded at 25-round intervals, multi-class classification accuracy is defined as:
\begin{equation}
CA = \frac{\text{Number of Correct Predictions}}{\text{Total Number of Predictions}}
\end{equation}

\subsubsection{Group Accuracy (GA)}
To quantify fairness across heterogeneous devices, clients are partitioned into three equal-sized resource tiers (weak, medium, strong) based on computational capability~\cite{cocofl_2023}. Group Accuracy ($GA$) evaluates whether resource-constrained devices effectively contribute to global convergence under resource-correlated non-IID distributions:
\begin{align}
CA_c &= \frac{\text{Correct predictions of class } c}{\text{Total predictions of class } c} \\
\text{density}_{c,g} &= \frac{\text{Samples in class } c \text{ for group } g}{\text{Total samples in group } g} \\
GA &= \sum_{c} \left( CA_c \times \text{density}_{c,g} \right)
\end{align}
The global fairness metric is evaluated every 25 rounds as $GA = [GA_{\text{weak}}, GA_{\text{medium}}, GA_{\text{strong}}]$.

\subsubsection{Cross-Entropy Loss}
Model confidence is assessed at each round on the global test set using PyTorch's mean cross-entropy loss:
\begin{equation}
\mathcal{L}(x, y) = -\frac{1}{N} \sum_{n=1}^{N} \log \frac{\exp(x_{n, y_n})}{\sum_{c=1}^{C} \exp(x_{n, c})}
\end{equation}
where $N$ is the minibatch size, $C$ is the class count ($c \in [0, C-1]$), and $x_{n, y_n}$ represents the logit for target class $y_n$.

\subsubsection{Total Training Time}
End-to-end wall-clock execution time is recorded using smart progress tracking via the \texttt{tqdm} library upon complete execution of all communication rounds.

\subsubsection{Training Evenness and Submodel Size}
To monitor global parameter balance and capacity utilization~\cite{fedrolex_2022}:
\begin{itemize}
    \item \textbf{Training Evenness:} Tracks the appearance array $[N_{b_0}, N_{b_1}, \dots, N_{b_n}]$ denoting how many times block $b_n \in w_{\text{train}}$ was updated across rounds, broken down by device resource tiers.
    \item \textbf{Submodel Size:} Quantifies the distribution of active trained blocks per device $|w_{\text{train}}| \in [1, 2, \dots, N]$, illustrating structural selection efficiency across weak, medium, and strong device tiers.
\end{itemize}

\subsection{Evaluation Scenarios}
\label{ssec:scenarios}

A total of 28 distinct experimental configurations were evaluated. Each configuration was executed over 10 independent runs to account for stochastic variation. Hyperparameters such as learning rate ($\text{lr}$) and scheduling ($\text{lr\_schedule}$) strictly mirrored baseline parameters in~\cite{cocofl_2023}. Table~\ref{tab:eval_params} summarizes the parameter space.

\begin{table}[t]
\caption{Experimental Parameter Space and Benchmark Configuration}
\label{tab:eval_params}
\centering
\resizebox{\columnwidth}{!}{%
\begin{tabular}{ll}
\hline
\textbf{Evaluation Parameter} & \textbf{Configured Values} \\ \hline
Device Resource Distribution & Gaussian, Uniform \\
Neural Network Models        & DenseNet-40, ResNet-18 \\
Datasets                     & CIFAR-10, FEMNIST \\
Data Distribution            & IID, Non-IID ($\beta=0.1$), RC-Non-IID ($\beta=0.1$) \\
Device Clusters ($N_{CL}$)   & 6 (Empirically fixed) \\
Communication Rounds ($R$)   & 100--1000 rounds \\ \hline
\end{tabular}%
}
\end{table}

\subsubsection{Device Resource Distribution}
Device capabilities ($T, S, M$) are synthetic resource limits initialized under two assumptions:
\begin{enumerate}
    \item The least capable device can train at least the minimum single-block unit $u_1$:
    \begin{equation}
    \text{min\_re} = \max(T(NN_1)), \max(S(NN_1)), \max(M(NN_1))
    \end{equation}
    \item High-end devices can exceed full model training demands ($\text{max\_re} = 1.3 \times [T_{NN}, S_{NN}, M_{NN}]$), ensuring valid clusters capable of full model execution.
\end{enumerate}
Distributions were generated using \texttt{numpy.random.default\_rng}. For Uniform, bounds were set to $[\text{min\_re}, \text{max\_re}]$. For Gaussian, $\mu = \text{min\_re} + \frac{\text{max\_re} - \text{min\_re}}{2}$ and $\sigma = \frac{\text{max\_re} - \text{min\_re}}{4}$, with out-of-bound samples clipped to $\text{min\_re}$.

\subsubsection{Models and Structural Partitioning}
\begin{itemize}
    \item \textbf{ResNet-18~\cite{resnet}:} Comprises 18 layers grouped into 10 block units (input/output blocks + 4 main stages with two 2-layer residual blocks each).
    \item \textbf{DenseNet-40~\cite{densenet}:} Comprises 40 layers grouped into 22 block units (3 dense blocks of 12 layers each, plus input, output, and 2 transition blocks).
\end{itemize}
In both architectures, repeating inner blocks and DenseNet transition layers were candidates for quantization and freezing during partial training, whereas primary input/output layers were frozen without quantization.

\subsubsection{Datasets and Data Partitioning}
\begin{itemize}
    \item \textbf{CIFAR-10~\cite{cifar}:} 60,000 $32\times32$ color images across 10 classes (50,000 train / 10,000 test), evaluated using DenseNet-40.
    \item \textbf{FEMNIST~\cite{femnist}:} 814,277 $28\times28$ images across 62 classes (handwritten digits and letters), resized to $32\times32\times3$ and evaluated using ResNet-18.
\end{itemize}
Data was partitioned into: (i) \textbf{IID}, (ii) \textbf{Non-IID} using Dirichlet partitioning with concentration parameter $\beta = 0.1$, and (iii) \textbf{Resource-Correlated Non-IID (RC-Non-IID)} ($\beta = 0.1$) where label skew correlates with device resource groups~\cite{maeng_rcnoniid_2022}.

\subsubsection{Clustering and Communication Horizon}
Preliminary hyperparameter search over $N_{CL} \in [2, 10]$ under Gaussian/IID conditions identified $N_{CL} = 6$ as optimal for maximizing convergence accuracy. The round horizon $R$ was set to 100 for ResNet-18/FEMNIST (where convergence plateaued early) and 500 for DenseNet-40/CIFAR-10. Extended 1,000-round benchmarks were conducted on Gaussian/IID and RC-Non-IID setups to evaluate asymptotic behavior.

\section{Results}
\label{sec:results}
The section presents the findings of UnitFL compared across device distribution, data distribution, and training evenness, evaluated against the benchmark algorithm CoCoFL. To ensure conciseness, metrics are averaged over five experimental runs per NN+dataset combination (DenseNet-40/CIFAR-10 and ResNet-18/FEMNIST) alongside standard deviations. The 1,000-round DenseNet-40 runs are analyzed separately to avoid overestimating parameter accuracy when aggregated with partial runs.

\subsection{Data Distribution and Fairness Analysis} \label{sec:data-dist-fairness}

This section evaluates the impact of data distribution settings and device resource heterogeneity on model performance, focusing on global accuracy, loss, average runtime, and group accuracy across different neural network and dataset configurations.

\subsubsection{Global Model Performance Across Data Distributions}

Preserving the grouping by algorithm, the results are compared across the three data distribution simulations (\textit{iid}, \textit{non-iid@0.1}, and \textit{rc@0.1}) for all configurations in Table \ref{tab:combined-dad}.

\begin{table*}[!ht]
    \centering
    \small
    \begin{tabular}{llccc}
    \hline
    \textbf{Configuration} & \textbf{Parameters} & \textbf{Global Model Accuracy} & \textbf{Loss} & \textbf{Average Runtime} \\ \hline
    \multirow{9}{*}{\makecell[l]{DenseNet-40 \\ + CIFAR-10}} 
    & \textit{iid} & 0.790 $\pm$ 0.005 & 0.0012 $\pm$ 0.0000 & 03:08:00 \\ 
    & \quad CoCoFL & \textbf{0.811 $\pm$ 0.004} & \textbf{0.0011 $\pm$ 0.0000} & \textbf{02:53:36} \\ 
    & \quad UnitFL & 0.769 $\pm$ 0.006 & 0.0013 $\pm$ 0.0001 & 03:22:23 \\ \cline{2-5}
    & \textit{non-iid@0.1} & 0.479 $\pm$ 0.046 & 0.0029 $\pm$ 0.0002 & 02:47:13 \\ 
    & \quad CoCoFL & 0.461 $\pm$ 0.055 & 0.0030 $\pm$ 0.0002 & 02:50:28 \\ 
    & \quad UnitFL & \textbf{0.498 $\pm$ 0.036} & \textbf{0.0028 $\pm$ 0.0001} & \textbf{02:43:58} \\ \cline{2-5}
    & \textit{rc@0.1} & 0.527 $\pm$ 0.096 & 0.0027 $\pm$ 0.0005 & 02:39:19 \\ 
    & \quad CoCoFL & \textbf{0.566 $\pm$ 0.079} & \textbf{0.0024 $\pm$ 0.0004} & 02:47:25 \\ 
    & \quad UnitFL & 0.489 $\pm$ 0.113 & 0.0029 $\pm$ 0.0007 & \textbf{02:31:12} \\ \hline
    \multirow{9}{*}{\makecell[l]{ResNet-18 \\ + FEMNIST}} 
    & \textit{iid} & 0.854 $\pm$ 0.002 & 0.0009 $\pm$ 0.0000 & 06:18:42 \\ 
    & \quad CoCoFL & \textbf{0.855 $\pm$ 0.002} & 0.0009 $\pm$ 0.0000 & 07:03:05 \\ 
    & \quad UnitFL & 0.854 $\pm$ 0.003 & 0.0009 $\pm$ 0.0000 & \textbf{05:34:19} \\ \cline{2-5}
    & \textit{non-iid@0.1} & 0.675 $\pm$ 0.040 & 0.0025 $\pm$ 0.0002 & 06:32:00 \\ 
    & \quad CoCoFL & \textbf{0.682 $\pm$ 0.034} & \textbf{0.0024 $\pm$ 0.0003} & 07:26:37 \\ 
    & \quad UnitFL & 0.669 $\pm$ 0.043 & 0.0025 $\pm$ 0.0002 & \textbf{05:37:22} \\ \cline{2-5}
    & \textit{rc@0.1} & 0.624 $\pm$ 0.089 & 0.0026 $\pm$ 0.0006 & 06:15:39 \\ 
    & \quad CoCoFL & \textbf{0.650 $\pm$ 0.058} & \textbf{0.0024 $\pm$ 0.0004} & 06:52:45 \\ 
    & \quad UnitFL & 0.598 $\pm$ 0.119 & 0.0027 $\pm$ 0.0009 & \textbf{05:38:34} \\ \hline
    \multirow{6}{*}{\makecell[l]{DenseNet-40 \\ + CIFAR-10 \\ (1000 rounds)}} 
    & \textit{iid} & 0.815 $\pm$ 0.005 & 0.0011 $\pm$ 0.0000 & 05:39:16 \\ 
    & \quad CoCoFL & \textbf{0.831 $\pm$ 0.003} & \textbf{0.0010 $\pm$ 0.0000} & 06:07:40 \\ 
    & \quad UnitFL & 0.799 $\pm$ 0.007 & 0.0012 $\pm$ 0.0000 & \textbf{05:10:52} \\ \cline{2-5}
    & \textit{rc@0.1} & 0.575 $\pm$ 0.089 & 0.0023 $\pm$ 0.0005 & 05:25:55 \\ 
    & \quad CoCoFL & \textbf{0.658 $\pm$ 0.053} & \textbf{0.0019 $\pm$ 0.0003} & 05:49:41 \\ 
    & \quad UnitFL & 0.491 $\pm$ 0.124 & 0.0027 $\pm$ 0.0007 & \textbf{05:02:09} \\ \hline
    \end{tabular}
    \caption{Global accuracy, loss, and average runtime across different model configurations and data distributions. The better performer in each scenario is highlighted in bold. Global model accuracy and loss are presented as mean $\pm$ standard deviation.}
    \vspace{0.2em}
    \label{tab:combined-dad}
\end{table*}

As expected, the \textit{iid} data distribution achieves the highest classification accuracy (CA) across all models, differing from non-\textit{iid} settings by up to 35\% for DenseNet-40 and roughly 20\% for ResNet-18. Training on \textit{rc@0.1} data reveals that CoCoFL handles resource-constrained distributions robustly, showing a more than 10\% CA increase over standard non-\textit{iid} data for DenseNet-40. Conversely, UnitFL exhibits higher standard deviations and instability on \textit{rc@0.1} data. 

Comparing algorithmic efficiency, CoCoFL generally achieves better accuracy, particularly for \textit{iid} and \textit{rc@0.1} cases, whereas UnitFL excels when training DenseNet-40 on standard non-\textit{iid} data. Across nearly all experiments, UnitFL maintains a considerably lower average runtime, whereas loss values directly mirror accuracy trends (lower loss corresponding to higher CA). Extending DenseNet-40 training to 1000 rounds reinforces CoCoFL's advantage in precision under resource-constrained settings.

\subsubsection{Group Accuracy and Resource Fairness} \label{sec:ga-res}

Group accuracy (GA) quantifies the fairness perspective by comparing contributions from devices with varying resources under the resource-constrained non-\textit{iid} (\textit{rc@0.1}) distribution. The metrics are segmented into low, medium, and high device resource groups in Table \ref{tab:combined-ga}.

\begin{table*}[!ht]
    \centering
    \small
    \begin{tabular}{llcccc}
    \hline
    \textbf{Configuration} & \textbf{Parameters} & \textbf{GA - Low} & \textbf{GA - Medium} & \textbf{GA - High} & \textbf{Average Runtime} \\ \hline
    \multirow{6}{*}{\makecell[l]{DenseNet-40 \\ + CIFAR-10}} 
    & \textit{Gaussian} & 0.28117 & 0.52718 & 0.63953 & 02:37:12 \\ 
    & \quad CoCoFL & \textbf{0.32046} & \textbf{0.63360} & \textbf{0.64748} & \textbf{02:37:03} \\ 
    & \quad UnitFL & 0.24188 & 0.42076 & 0.63158 & 02:37:20 \\ \cline{2-6}
    & \textit{Uniform} & 0.26187 & 0.63869 & 0.69726 & 02:41:25 \\ 
    & \quad CoCoFL & 0.25916 & 0.61006 & \textbf{0.72014} & 02:57:46 \\ 
    & \quad UnitFL & \textbf{0.26458} & \textbf{0.66732} & 0.67438 & \textbf{02:25:05} \\ \hline
    \multirow{6}{*}{\makecell[l]{ResNet-18 \\ + FEMNIST}} 
    & \textit{Gaussian} & 0.40956 & 0.67102 & 0.84602 & 06:22:17 \\ 
    & \quad CoCoFL & 0.39050 & \textbf{0.74294} & 0.83184 & 07:28:38 \\ 
    & \quad UnitFL & \textbf{0.42862} & 0.59910 & \textbf{0.86020} & \textbf{05:15:55} \\ \cline{2-6}
    & \textit{Uniform} & 0.34909 & 0.60817 & 0.84938 & 06:09:02 \\ 
    & \quad CoCoFL & \textbf{0.36932} & \textbf{0.71052} & 0.84534 & 06:16:53 \\ 
    & \quad UnitFL & 0.32886 & 0.50582 & \textbf{0.85342} & \textbf{06:01:12} \\ \hline
    \makecell[l]{DenseNet-40 \\ + CIFAR-10 \\ (1000 rounds)} 
    & CoCoFL & \textbf{0.50990} & \textbf{0.75912} & \textbf{0.70768} & 05:49:41 \\ 
    & UnitFL & 0.24760 & 0.56650 & 0.65438 & \textbf{02:02:09} \\ \hline
    \end{tabular}
    \caption{Group accuracy averages for low, medium, and high capability devices under rc-non-\textit{iid} distribution. The better performer in each category between CoCoFL and UnitFL is highlighted in bold.}
    \vspace{0.2em}
    \label{tab:combined-ga}
\end{table*}

The group accuracy scores reveal that Uniform device distributions generally yield higher GA values for DenseNet-40, whereas Gaussian device distributions favor ResNet-18. Under Gaussian simulation, CoCoFL significantly outperforms UnitFL in low and medium resource groups for DenseNet-40. For ResNet-18, UnitFL excels in high-power devices, but CoCoFL maintains a decisive 20\% to 25\% advantage in the medium resource group. 

Extending the training to 1000 rounds confirms that medium-resource devices orchestrating through UnitFL experience persistent inefficiency, driving down overall accuracy. Ultimately, while UnitFL remains the faster alternative, CoCoFL's superior performance in resource-constrained and medium-capacity device groups cements its status as the more robust algorithm overall.

\subsection{Training Evenness and Efficiency Analysis} \label{sec:training-evenness}

This section evaluates the algorithms' ability to achieve even global parameter training and investigates overall training efficiency using representative experimental runs. 

\subsubsection{Global Training Evenness and Submodel Utilization}

\begin{figure}
  \centering
  \includegraphics[width=0.8\linewidth]{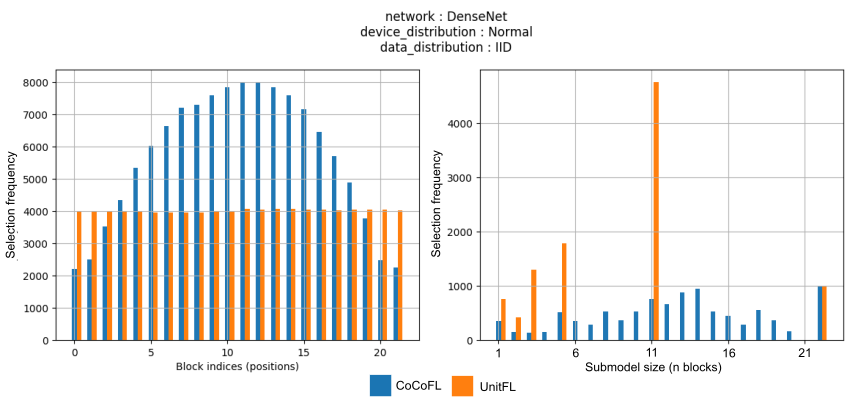}
  \caption{Training evenness (left) and submodel sizes (right) graphs for CoCoFL and UnitFL (DenseNet-40, Gaussian).}
  \small
  The selection frequency (y-axis) is presented along with the block indices or submodel sizes (measured in number of blocks) on the x-axis. Device distribution: Gaussian, N rounds: 1000.
  \label{fig:densenet-distr}
\end{figure}

While individual experimental cases vary, they share repetitive structural patterns. Figure \ref{fig:densenet-distr} illustrates the training evenness (left) and submodel size (right) graphs for a DenseNet-40 + CIFAR-10 experiment (1000 rounds, \textit{iid} data, Gaussian device distribution). Note that data distribution impacts neither training evenness nor submodel sizes, as the examined FL techniques select configurations independently of data properties.

The training evenness graph shows that UnitFL achieves an even distribution, training each block approximately the same number of times. Conversely, CoCoFL exhibits a Gaussian-like training profile, training border blocks up to four times less frequently than middle blocks (with 16 of 22 blocks trained more often under CoCoFL). Overall, CoCoFL trains global parameters to a greater extent, reflected by average block selection frequencies of 5661 for CoCoFL versus 4012 for UnitFL. 

The submodel sizes (Figure \ref{fig:densenet-distr}, right) clarify this disparity: while UnitFL repeatedly selects rigid submodel sizes dictated by cluster unit boundaries, CoCoFL's greedy heuristic enables devices to choose the largest possible submodels. This yields greater parameter training efficiency at the cost of training evenness.

\begin{figure}
  \centering
  \includegraphics[width=0.7\linewidth]{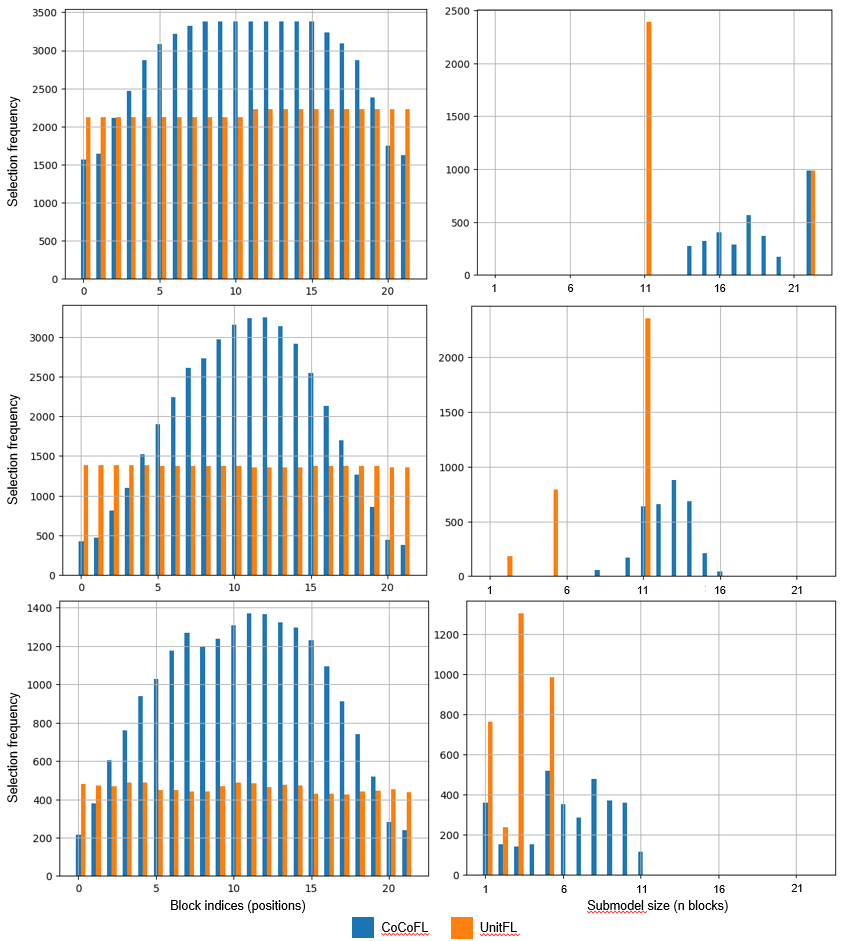}
  \caption{Per-group training evenness (left) and submodel sizes (right) graphs for CoCoFL and UnitFL (DenseNet-40, Gaussian).}
  \small
  The selection frequency (y-axis) is presented along with the block indices or submodel sizes (measured in number of blocks) on the x-axis. Upper row: strong devices, middle row: medium devices, bottom row: weak devices. Device distribution: Gaussian, N rounds: 1000.
  \label{fig:densenet-distr-g}
\end{figure}

To examine resource-specific behavior, Figure \ref{fig:densenet-distr-g} splits these metrics across low, medium, and high capability device groups.

Strong devices frequently train the full network, naturally ensuring more even selection and closer alignment between CoCoFL and UnitFL. For low- and medium-power devices, CoCoFL introduces uneven selection (up to a 7-fold difference between border and middle blocks) but significantly outperforms UnitFL in total middle-block training counts. This drives increased overall performance, while UnitFL underutilizes device capabilities to enforce strict evenness.

\subsubsection{Convergence Progress and Impact of Uniform Distributions}

\begin{figure}
  \centering
  \includegraphics[width=0.8\linewidth]{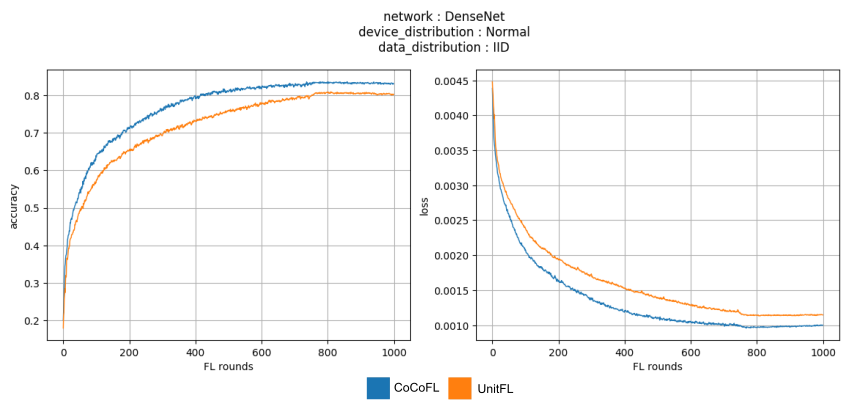}
  \caption{The graphs show the training progress relative to the number of completed rounds on the x-axis (DenseNet-40, Gaussian).}
  \small
  The left graph shows the CA metric, while the right graph shows the loss. Data distribution: iid, device distribution: Gaussian, N rounds: 1000.
  \label{fig:densenet-accloss}
\end{figure}

To understand how training evenness affects convergence, Figure \ref{fig:densenet-accloss} tracks accuracy and loss over training rounds for the DenseNet-40 Gaussian setup.

CoCoFL's greedy policy drives faster initial convergence up to round 400, after which UnitFL partially closes the performance gap as metrics stabilize due to learning rate scheduling.

\begin{figure}
  \centering
  \includegraphics[width=0.8\linewidth]{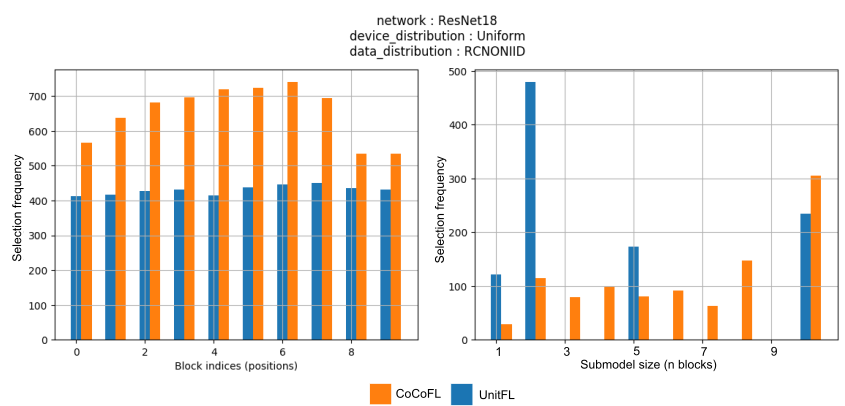}
  \caption{Training evenness (left) and submodel sizes (right) graphs for CoCoFL and UnitFL (ResNet-18, Uniform).}
  \small
  The selection frequency (y-axis) is presented along with the block indices or submodel sizes (measured in number of blocks) on the x-axis. Device distribution: Uniform, N rounds: 100.
  \label{fig:resnet-distr}
\end{figure}

\begin{figure}
  \centering
  \includegraphics[width=0.8\linewidth]{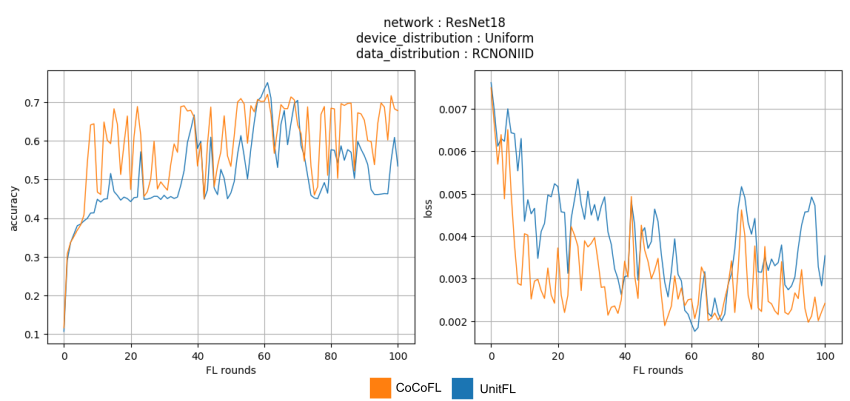}
  \caption{The graphs show the training progress relative to the number of completed rounds on the x-axis (ResNet-18, Uniform).}
  \small
  The left graph shows the CA metric, while the right graph shows the loss. Data distribution: rc-non-iid, device distribution: Uniform, N rounds: 100.
  \label{fig:resnet-accloss}
\end{figure}

For ResNet-18 + FEMNIST (100 rounds, \textit{rc-non-iid} data, Uniform distribution; Figures \ref{fig:resnet-distr} and \ref{fig:resnet-accloss}), the disparity in block representation is less pronounced due to the network's fewer total blocks. Nevertheless, CoCoFL trains each block more frequently by fully leveraging device capabilities, whereas UnitFL selects suboptimal submodel sizes. Interestingly, despite these efficiency differences, both algorithms achieve rapid convergence within 20 rounds before hitting unstable stagnation typical of \textit{rc-non-iid} data.

\begin{figure}
  \centering
  \includegraphics[width=0.8\linewidth]{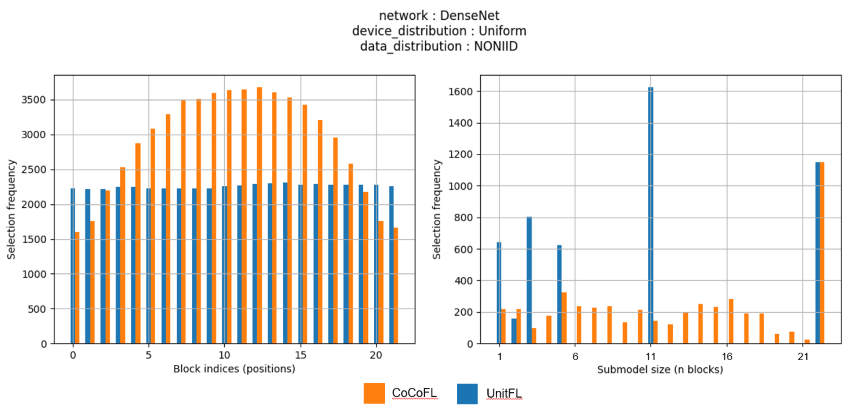}
  \caption{Training evenness (left) and submodel sizes (right) graphs for CoCoFL and UnitFL (DenseNet-40, Uniform).}
  \small
  The selection frequency (y-axis) is presented along with the block indices or submodel sizes (measured in number of blocks) on the x-axis. Device distribution: Uniform, N rounds: 500.
  \label{fig:densenet-u-distr}
\end{figure}

\begin{figure}
  \centering
  \includegraphics[width=0.7\linewidth]{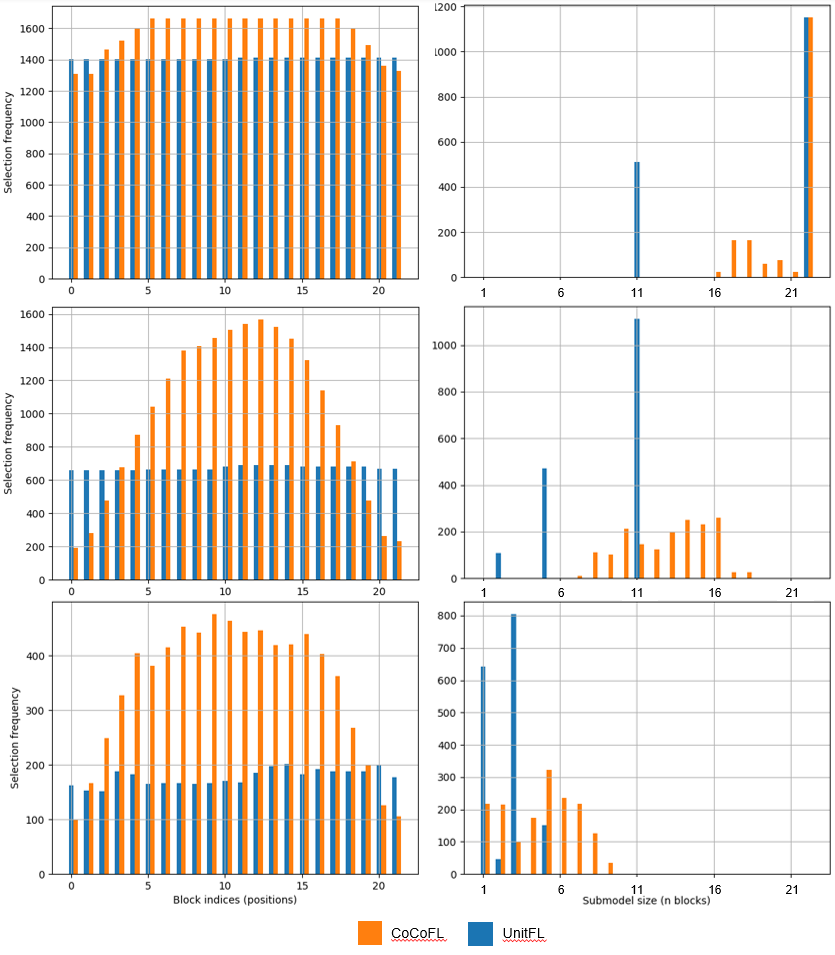}
  \caption{Training evenness (left) and submodel sizes (right) graphs for CoCoFL and UnitFL (DenseNet-40, Uniform).}
  \small
  The selection frequency (y-axis) is presented along with the block indices or submodel sizes (measured in number of blocks) on the x-axis. Upper row: strong devices, middle row: medium devices, bottom row: weak devices. Model: DenseNet-40 Device distribution: Uniform, N rounds: 500.
  \label{fig:densenet-distr-u-g}
\end{figure}

\begin{figure}
  \centering
  \includegraphics[width=0.8\linewidth]{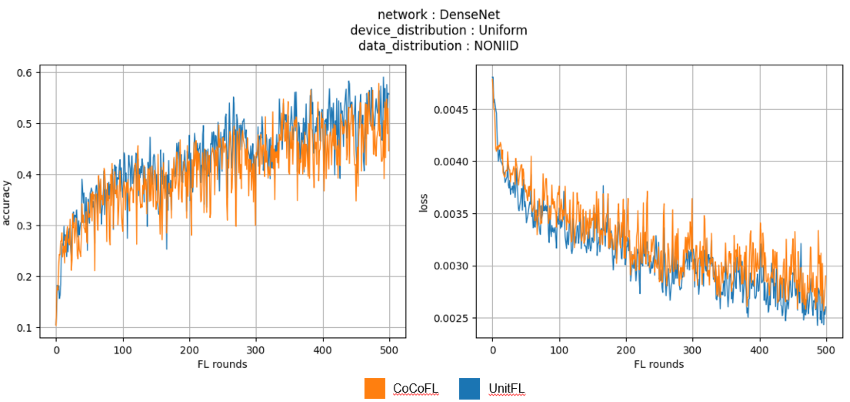}
  \caption{The graphs show the training progress relative to the number of completed rounds on the x-axis (DenseNet-40, Uniform).}
  \small
  The left graph shows the CA metric, while the right graph shows the loss. Data distribution: non-iid, device distribution: Uniform, N rounds: 500.
  \label{fig:densenet-u-accloss}
\end{figure}

Evaluating DenseNet-40 under Uniform device distributions (500 rounds, non-\textit{iid} data; Figures \ref{fig:densenet-u-distr}, \ref{fig:densenet-distr-u-g}, and \ref{fig:densenet-u-accloss}) reveals that Uniform distributions decrease the performance gap in total trained blocks between the two algorithms compared to Gaussian settings. 

While CoCoFL maintains an advantage in middle-block training for weak and medium devices, UnitFL exhibits higher overall efficiency (selecting each block $>1000$ times) and maintains a slight performance advantage in non-\textit{iid} Uniform scenarios, suggesting training evenness is particularly beneficial under non-\textit{iid} conditions.

\subsubsection{Summary}

While CoCoFL relies on a greedy selection policy that maximizes block utilization—resulting in a structural bias that over-prioritizes middle blocks and neglects crucial input/output boundaries as network depth and Gaussian distributions scale—UnitFL champions robust training equity. By guaranteeing balanced participation across all layers and scenarios, UnitFL avoids localized bottlenecks and emerges as a significantly more reliable and valuable paradigm in challenging non-\textit{iid} environments with Uniform device distributions.

\section{Conclusion}
\label{sec:conclusion}

This work explored partitioning-based federated learning settings, addressing challenges such as client drift from uneven global parameter training, fairness, and execution efficiency. While dropout-based methods and algorithms like CoCoFL leverage layer freezing, quantization, and greedy heuristics to adapt to heterogeneous device capabilities, they often bias global updates toward strong devices, suffer from high client-matching overhead, and exhibit uneven parameter training. To overcome these limitations, the UnitFL algorithm was developed. UnitFL replaces heavy greedy matching with an in-advance heuristic using a rolling-window unit distribution, guaranteeing training evenness while reducing computational overhead.

Extensive evaluations across DenseNet-40 and ResNet-18 configurations with Gaussian and Uniform device resource distributions yielded several key findings regarding the research questions:
\begin{itemize}
    \item \textbf{Training Evenness, Fairness, and Accuracy:} Ensuring training evenness promotes stable convergence, occasionally outperforming CoCoFL on non-\textit{iid} data, but introduces efficiency trade-offs. CoCoFL utilizes weak and medium devices more effectively for superior overall classification and group accuracy, whereas UnitFL's conservative matching currently underutilizes lower-power devices.
    \item \textbf{Training Time and Efficiency:} Pre-allocating tasks eliminates per-round computation overhead, allowing UnitFL to achieve significantly faster overall execution times than CoCoFL across nearly all configurations.
    \item \textbf{Impact of Device Distributions:} Gaussian and Uniform device distributions produce distinct performance patterns. Uniform distributions generally favor training by including more high-power devices, which diminishes CoCoFL's parameter training unevenness and boosts UnitFL's overall efficiency.
\end{itemize}

Overall, UnitFL successfully demonstrates that structural training evenness and lower runtime overhead are achievable in heterogeneous FL. Future work will focus on integrating hybrid greedy-heuristic mechanisms and dynamic cluster allocation to improve low-power device utilization without sacrificing training evenness.

\bibliographystyle{cas-model2-names}

\bibliography{cas-refs}

@STRING{apr = {April}}

@INPROCEEDINGS{helios_2021,
  author={Xu, Zirui and Yu, Fuxun and Xiong, Jinjun and Chen, Xiang},
  booktitle={2021 58th ACM/IEEE Design Automation Conference (DAC)}, 
  title={Helios: Heterogeneity-Aware Federated Learning with Dynamically Balanced Collaboration}, 
  year={2021},
  volume={},
  number={},
  pages={997-1002},
  doi={10.1109/DAC18074.2021.9586241}}

@inproceedings{
heterofl_2021,
title={Hetero{FL}: Computation and Communication Efficient Federated Learning for Heterogeneous Clients},
author={Enmao Diao and Jie Ding and Vahid Tarokh},
booktitle={International Conference on Learning Representations},
year={2021},
url={https://openreview.net/forum?id=TNkPBBYFkXg}
}

@article{continuum_2024,
title = {The computing continuum: From IoT to the cloud},
journal = {Internet of Things},
volume = {27},
pages = {101272},
year = {2024},
issn = {2542-6605},
doi = {https://doi.org/10.1016/j.iot.2024.101272},
url = {https://www.sciencedirect.com/science/article/pii/S2542660524002130},
author = {Auday Al-Dulaimy and Matthijs Jansen and Bjarne Johansson and Animesh Trivedi and Alexandru Iosup and Mohammad Ashjaei and Antonino Galletta and Dragi Kimovski and Radu Prodan and Konstantinos Tserpes and George Kousiouris and Chris Giannakos and Ivona Brandic and Nawfal Ali and André B. Bondi and Alessandro V. Papadopoulos}
}

@InProceedings{mcmahan_2017,
  title = 	 {{Communication-Efficient Learning of Deep Networks from Decentralized Data}},
  author = 	 {McMahan, Brendan and Moore, Eider and Ramage, Daniel and Hampson, Seth and Arcas, Blaise Aguera y},
  booktitle = 	 {Proceedings of the 20th International Conference on Artificial Intelligence and Statistics},
  pages = 	 {1273--1282},
  year = 	 {2017},
  editor = 	 {Singh, Aarti and Zhu, Jerry},
  volume = 	 {54},
  series = 	 {Proceedings of Machine Learning Research},
  month = 	 {20--22 Apr},
  publisher =    {PMLR},
  url = 	 {https://proceedings.mlr.press/v54/mcmahan17a.html}
}

@inproceedings{fjord_2021,
 author = {Horv\'{a}th, Samuel and Laskaridis, Stefanos and Almeida, Mario and Leontiadis, Ilias and Venieris, Stylianos and Lane, Nicholas},
 booktitle = {Advances in Neural Information Processing Systems},
 editor = {M. Ranzato and A. Beygelzimer and Y. Dauphin and P.S. Liang and J. Wortman Vaughan},
 pages = {12876--12889},
 publisher = {Curran Associates, Inc.},
 title = {FjORD: Fair and Accurate Federated Learning under heterogeneous targets with Ordered Dropout},
 url = {https://proceedings.neurips.cc/paper_files/paper/2021/file/6aed000af86a084f9cb0264161e29dd3-Paper.pdf},
 volume = {34},
 year = {2021}
}

@article{distreal_rapp_2022, title={DISTREAL: Distributed Resource-Aware Learning in Heterogeneous Systems}, volume={36}, url={https://ojs.aaai.org/index.php/AAAI/article/view/20778}, DOI={10.1609/aaai.v36i7.20778}, abstractNote={We study the problem of distributed training of neural networks (NNs) on devices with heterogeneous, limited, and time-varying availability of computational resources. We present an adaptive, resource-aware, on-device learning mechanism, DISTREAL, which is able to fully and efficiently utilize the available resources on devices in a distributed manner, increasing the convergence speed. This is achieved with a dropout mechanism that dynamically adjusts the computational complexity of training an NN by randomly dropping filters of convolutional layers of the model. Our main contribution is the introduction of a design space exploration (DSE) technique, which finds Pareto-optimal per-layer dropout vectors with respect to resource requirements and convergence speed of the training. Applying this technique, each device is able to dynamically select the dropout vector that fits its available resource without requiring any assistance from the server. We implement our solution in a federated learning (FL) system, where the availability of computational resources varies both between devices and over time, and show through extensive evaluation that we are able to significantly increase the convergence speed over the state of the art without compromising on the final accuracy.}, number={7}, journal={Proceedings of the AAAI Conference on Artificial Intelligence}, author={Rapp, Martin and Khalili, Ramin and Pfeiffer, Kilian and Henkel, Jörg}, year={2022}, month={Jun.}, pages={8062-8071} }

@inproceedings{fd_caldas,title	= {Expanding the Reach of Federated Learning by Reducing Client Resource Requirements},author	= {Sebastian Caldas and Jakub Konečný and Brendan McMahan and Ameet Talwalkar},year	= {2018},URL	= {https://arxiv.org/abs/1812.07210}}

@ARTICLE{feddrop_2022,
  author={Wen, Dingzhu and Jeon, Ki-Jun and Huang, Kaibin},
  journal={IEEE Wireless Communications Letters}, 
  title={Federated Dropout—A Simple Approach for Enabling Federated Learning on Resource Constrained Devices}, 
  year={2022},
  volume={11},
  number={5},
  pages={923-927},
  doi={10.1109/LWC.2022.3149783}}

@inproceedings{fedrolex_2022,
 author = {Alam, Samiul and Liu, Luyang and Yan, Ming and Zhang, Mi},
 booktitle = {Advances in Neural Information Processing Systems},
 editor = {S. Koyejo and S. Mohamed and A. Agarwal and D. Belgrave and K. Cho and A. Oh},
 pages = {29677--29690},
 publisher = {Curran Associates, Inc.},
 title = {FedRolex: Model-Heterogeneous Federated Learning with Rolling Sub-Model Extraction},
 url = {https://proceedings.neurips.cc/paper_files/paper/2022/file/bf5311df07f3efce97471921e6d2f159-Paper-Conference.pdf},
 volume = {35},
 year = {2022}
}

@article{
cocofl_2023,
title={CoCo{FL}: Communication- and Computation-Aware Federated Learning via Partial {NN} Freezing and Quantization},
author={Kilian Pfeiffer and Martin Rapp and Ramin Khalili and Joerg Henkel},
journal={Transactions on Machine Learning Research},
issn={2835-8856},
year={2023},
url={https://openreview.net/forum?id=XJIg4kQbkv},
note={}
}

@ARTICLE{ringsfl,
  author={Shen, Jinglong and Cheng, Nan and Wang, Xiucheng and Lyu, Feng and Xu, Wenchao and Liu, Zhi and Aldubaikhy, Khalid and Shen, Xuemin},
  journal={IEEE Transactions on Mobile Computing}, 
  title={RingSFL: An Adaptive Split Federated Learning Towards Taming Client Heterogeneity}, 
  year={2024},
  volume={23},
  number={5},
  pages={5462-5478},
  doi={10.1109/TMC.2023.3309633}}

@article{femnist,
  author       = {Sebastian Caldas and
                  Peter Wu and
                  Tian Li and
                  Jakub Kone{\v{c}}n{\'y} and
                  H. Brendan McMahan and
                  Virginia Smith and
                  Ameet Talwalkar},
  title        = {{LEAF:} {A} Benchmark for Federated Settings},
  journal      = {CoRR},
  volume       = {abs/1812.01097},
  year         = {2018},
  url          = {http://arxiv.org/abs/1812.01097},
  eprinttype    = {arXiv},
  eprint       = {1812.01097},
  bibsource    = {dblp computer science bibliography, https://dblp.org}
}

@article{cifar,
author = {Krizhevsky, Alex},
year = {2012},
month = {05},
pages = {},
title = {Learning Multiple Layers of Features from Tiny Images},
journal = {University of Toronto}
}

@INPROCEEDINGS{resnet,
  author={He, Kaiming and Zhang, Xiangyu and Ren, Shaoqing and Sun, Jian},
  booktitle={2016 IEEE Conference on Computer Vision and Pattern Recognition (CVPR)}, 
  title={Deep Residual Learning for Image Recognition}, 
  year={2016},
  volume={},
  number={},
  pages={770-778},
  doi={10.1109/CVPR.2016.90}}

@INPROCEEDINGS{densenet,
  author={Huang, Gao and Liu, Zhuang and Van Der Maaten, Laurens and Weinberger, Kilian Q.},
  booktitle={2017 IEEE Conference on Computer Vision and Pattern Recognition (CVPR)}, 
  title={Densely Connected Convolutional Networks}, 
  year={2017},
  volume={},
  number={},
  pages={2261-2269},
  doi={10.1109/CVPR.2017.243}}

@inproceedings{maeng_rcnoniid_2022,
author = {Maeng, Kiwan and Lu, Haiyu and Melis, Luca and Nguyen, John and Rabbat, Mike and Wu, Carole-Jean},
title = {Towards Fair Federated Recommendation Learning: Characterizing the Inter-Dependence of System and Data Heterogeneity},
year = {2022},
isbn = {9781450392785},
publisher = {Association for Computing Machinery},
address = {New York, NY, USA},
url = {https://doi.org/10.1145/3523227.3546759},
doi = {10.1145/3523227.3546759},
booktitle = {Proceedings of the 16th ACM Conference on Recommender Systems},
pages = {156–167},
numpages = {12},
location = {Seattle, WA, USA},
series = {RecSys '22}
}

@article{jumper2021highly,
  title={Highly accurate protein structure prediction with AlphaFold},
  author={Jumper, John and Evans, Richard and Pritzel, Alexander and Green, Tim and Figurnov, Michael and Ronneberger, Olaf and Tunyasuvunakool, Kathryn and Bates, Russ and {\v{Z}}{\'\i}dek, Augustin and Potapenko, Anna and others},
  journal={nature},
  volume={596},
  number={7873},
  pages={583--589},
  year={2021},
  publisher={Nature Publishing Group UK, London}
}

@article{li2020review,
  title={A review of applications in federated learning},
  author={Li, Li and Fan, Yuxi and Tse, Mike and Lin, Kuo-Yi},
  journal={Computers \& Industrial Engineering},
  volume={149},
  pages={106854},
  year={2020},
  publisher={Elsevier}
}



\end{document}